\documentclass[11pt,reqno]{amsart}

\usepackage[letterpaper,hmargin=1.155in,vmargin=1.06in,heightrounded]{geometry}
\usepackage[T1]{fontenc}
\usepackage{lmodern}
\usepackage{amssymb,mathtools}
\usepackage[expansion=false]{microtype}

\usepackage{needspace,xcolor}
\definecolor{linkblue}{RGB}{26,65,112}
\definecolor{citegreen}{RGB}{17,91,76}
\usepackage[colorlinks=true,linkcolor=linkblue,citecolor=citegreen,
            urlcolor=linkblue,bookmarksnumbered=true]{hyperref}
\hypersetup{
  pdftitle={Depth Separation for Norm-Constrained ReLU Networks and a Conjecture of Yang and Zhou},
  pdfauthor={Francesco Paolo Maiale},
  pdfsubject={Nonlinear approximation, variation spaces and metric entropy},
  pdfkeywords={ReLU networks, depth separation, Holder classes, product norms, metric entropy}
}
\usepackage[capitalise,nameinlink]{cleveref}

\newtheorem{theorem}{Theorem}[section]
\newtheorem{lemma}[theorem]{Lemma}
\newtheorem{proposition}[theorem]{Proposition}
\newtheorem{corollary}[theorem]{Corollary}
\theoremstyle{remark}
\newtheorem{remark}[theorem]{Remark}
\newcommand{\R}{\mathbb R}
\newcommand{\N}{\mathbb N}
\newcommand{\B}{\mathcal B}
\newcommand{\A}{\mathcal A}
\newcommand{\HH}{\mathcal H}
\newcommand{\NN}{\mathcal N}
\newcommand{\F}{\mathcal F}
\newcommand{\E}{\mathcal E}
\newcommand{\eps}{\varepsilon}
\newcommand{\ac}{\overline{\operatorname{aconv}}}
\newcommand{\supp}{\operatorname{supp}}
\newcommand{\norm}[1]{\lVert #1\rVert}
\newcommand{\nrm}[2]{\norm{#1}_{(#2)}}
\newcommand{\inftyN}[1]{\norm{#1}_\infty}
\newcommand{\mcov}{\mathcal N_{\mathrm{cov}}}
\newcommand{\BB}{\mathbb B^d}
\numberwithin{equation}{section}

\title[Depth Separation for Norm-Constrained ReLU Networks]
      {Depth Separation for Norm-Constrained ReLU Networks\\
       and a Conjecture of Yang and Zhou}

\author[F. P. Maiale]{Francesco Paolo Maiale}
\address{Division of Mathematics, Gran Sasso Science Institute,
  L'Aquila, Italy}
\email{francescopaolo.maiale@gssi.it}

\date{}

\begin{document}

\begin{abstract}
Yang and Zhou conjectured that their bound for uniform approximation of H\"older balls by ReLU networks is optimal in the norm budget at each fixed depth. We disprove this conjecture when the width may grow. The cost is a product of maximum absolute row sums, including biases, with each hidden factor taken to be at least one. In every dimension $d\ge 2$, two hidden layers improve the shallow rate for every smoothness $0<r<(d+3)/2$. On the planar Lipschitz ball, the error at budget $K$ is of order $K^{-2/3}$ for one hidden layer and $O(K^{-5/7})$ for two. The second layer lets the amplitude vary along each ridge. Averaging over ridge directions reduces the cost of representing these amplitudes. For a nonempty interval of smoothness, one fixed budget suffices for arbitrary accuracy, with polynomial width and a first layer common to the entire ball at each accuracy. For each $d,r$ in the stated range, we construct one target whose uniform error with two hidden layers is of strictly smaller order than its mean absolute error with one hidden layer at the same budget.
\end{abstract}

\maketitle

\section{Introduction}

How much can an additional hidden layer reduce the norm needed to approximate a smooth function? Consider the unit Lipschitz ball on the Euclidean unit disk. With one hidden layer, the worst-case uniform error at norm budget $K$ is of order $K^{-2/3}$, even if the width is unrestricted. Two hidden layers attain error $O(K^{-5/7})$ with polynomial width.

For smoother functions the distinction can be qualitative. On the same disk, consider the unit ball of $C^{2,9/20}$. With one hidden layer the budget required for accuracy $\eps$ grows as $\eps^{-1/49}$. With two hidden layers a fixed budget works for every $\eps>0$. A single function in this ball requires the full shallow budget even in mean absolute error.

Jiao, Wang and Yang \cite{JWY} studied uniform approximation under a product constraint on the norms of the affine layers. Yang and Zhou \cite{YZ} sharpened the bound by realizing shallow networks at greater depth. After Corollary~4.5, they conjectured that the dependence on the norm budget is optimal at each fixed depth. We disprove this conjecture for every fixed number of hidden layers greater than one when the width may grow.

\subsection{Network cost and approximation error}
Throughout, $d\ge2$. Let $\BB$ denote the closed Euclidean unit ball in $\R^d$ and $Q=[-1,1]^d$. Write $R(t)=\max(t,0)$ and apply $R$ componentwise. A network with $L$ hidden layers has the form
\[
 z_0=x,\qquad z_{j+1}=R(A_jz_j+b_j)\quad(0\le j<L),\qquad
 \phi(x)=A_L z_L+b_L.
\]
For an affine map set $s(A,b)=\max_i(\sum_k|A_{ik}|+|b_i|)$. Following \cite[Section~4.2]{YZ}, the cost of this realization is
\begin{equation}\label{eq:kappa}
 \kappa=s(A_L,b_L)\prod_{j=0}^{L-1}\max\{1,s(A_j,b_j)\}.
\end{equation}
Write $\NN(W,L,K)$ for the class of functions admitting such a realization with all hidden widths at most $W$ and $\kappa\le K$. Zero padding gives exact maximum width $W$. Only the hidden factors in \eqref{eq:kappa} have a floor of one. In our constructions the hidden rows have size at most one, so the output row carries the entire cost.

Write $r=k+\beta$ with $k\in\N_0$ and $0<\beta\le1$. On $\R^d$ use the norm
\[
 \norm{f}_{C^{k,\beta}}=
 \max\left\{
 \max_{|\nu|\le k}\inftyN{\partial^\nu f},
 \max_{|\nu|=k}\ \sup_{x\ne y}
       \frac{|\partial^\nu f(x)-\partial^\nu f(y)|}{|x-y|^\beta}
 \right\}.
\]
Denote by $\HH^r(\Omega)$ the unit ball for the restriction norm on $\Omega=\BB$ or $Q$, obtained by taking the infimum over global extensions. In particular, integer smoothness means Lipschitz continuity of the last derivatives. Unless specified, the domain for the approximation error is $\BB$. Put
\begin{align}
 \E_{L,r}(W,K)
  &=\sup_{f\in\HH^r(\BB)}
      \inf_{\phi\in\NN(W,L,K)}\norm{f-\phi}_{L^\infty(\BB)},\label{eq:error}\\
 E_{L,r}(K)&=\inf_{W\in\N}\E_{L,r}(W,K).\nonumber
\end{align}
At a given accuracy the width must be finite and common to all targets. The weights may depend on the target.

Set $\tau_d=(d+3)/2$. With $K$ in place of their $M$, Yang and Zhou \cite[Corollary 4.5]{YZ} proved for $0<r<\tau_d$ that
\begin{equation}\label{eq:yz}
  \E_{L,r}(W,K)\lesssim
     \max\{W^{-r/d},K^{-r/(\tau_d-r)}\}.
\end{equation}
The norm term dominates when $W\ge K^{d/(\tau_d-r)}$. In this regime optimality with respect to $K$ at fixed depth would preclude a strictly smaller order for $E_{L,r}(K)$. The upper bound \eqref{eq:yz} itself remains valid. We prove the matching shallow lower bound in~\cref{sec:shallow}.

\subsection{Main results}
Define
\begin{equation}\label{eq:threshold}
 \sigma_d=\tau_d-\frac{d-1}{4d+2},\qquad q_d=\max\{2,d-1\}.
\end{equation}
For $r>0$ and $n\ge2$ write
\begin{equation}\label{eq:budget}
 T_r(n)=\sum_{j=0}^{\lceil\log_2 n\rceil}2^{j(\sigma_d-r)}
 \asymp
 \begin{cases}
 n^{\sigma_d-r},&0<r<\sigma_d,\\
 1+\log n,&r=\sigma_d,\\
 1,&r>\sigma_d.
 \end{cases}
\end{equation}
Implicit constants may depend on $d,r$ and the fixed cutoffs, but are uniform over the target ball and the approximation scales.

\begin{theorem}[Separation by angular averaging]\label{th:main}
For every $r>0$ and $n\ge2$, two hidden layers suffice to attain
\begin{equation}\label{eq:upper}
        \E_{2,r}\big(W_n,C T_r(n)\big)\le C n^{-r}.
\end{equation}
With $S=n^r T_r(n)$ one may take $W_n\le C S^{q_d}$ and choose the first layer independently of the target. If the first layer may depend on the target, $W_n\le C S^4$ also suffices. These estimates hold on $Q$ as well. In particular, for every fixed $L\ge2$ and $0<r<\tau_d$,
\begin{equation}\label{eq:separation}
     E_{L,r}(K)=o\big(K^{-r/(\tau_d-r)}\big)
           \qquad(K\longrightarrow\infty).
\end{equation}
\end{theorem}

For $r<\sigma_d$ the error bound improves from $K^{-r/(\tau_d-r)}$ to $K^{-r/(\sigma_d-r)}$. At $r=\sigma_d$ it becomes exponentially small in $K$. For $r>\sigma_d$ the sum in \eqref{eq:budget} stays bounded as $n$ increases. We use $\sigma_d$ as a sufficient threshold for the construction and make no claim of optimality for two hidden layers.

\begin{corollary}[Separation at a fixed budget]\label[corollary]{cor:fixed}
Let $\sigma_d<r<\tau_d$. There is $K_0=K_0(d,r)$ such that for every $K\ge K_0$,
\begin{equation}\label{eq:fixed}
 E_{2,r}(K)=0,\qquad
 E_{1,r}(K)\asymp K^{-r/(\tau_d-r)}>0 .
\end{equation}
For each $0<\eps<1$, two hidden layers attain uniform error at most $\eps$ with budget $K_0$, width $O(\eps^{-q_d})$ and a first layer common to all targets.
\end{corollary}

Thus the entire H\"older ball lies in the uniform closure of the two-hidden-layer networks at budget $K_0$. The width and the common first layer may change with $\eps$.

A worst-case lower bound allows the target to change with $K$. To keep the target fixed, use normalized Lebesgue measure on $\BB$ and write
\[
  \F_L(K)=\bigcup_{W\in\N}\NN(W,L,K)|_{\BB},\qquad
  e_{L,p}(f,K)=\inf_{\phi\in\F_L(K)}\norm{f-\phi}_{L^p(\BB)}.
\]

\begin{theorem}[Separation for a single target]\label{th:single}
Let $0<r<\tau_d$. Set $\mu=0$ if $r\notin\N$ and choose any $\mu>1$ if $r\in\N$. There exists $f\in\HH^r(\BB)$ such that for every sufficiently large $K$,
\begin{equation}\label{eq:one}
    e_{1,1}(f,K)\ \gtrsim\
       K^{-r/(\tau_d-r)}
       (\log K)^{-\mu\tau_d/(\tau_d-r)} .
\end{equation}
The same function satisfies $e_{2,\infty}(f,K)=o(e_{1,1}(f,K))$ as $K\to\infty$. The implicit constant and the starting budget may depend on $d,r,\mu$.
\end{theorem}

In particular, for $\sigma_d<r<\tau_d$ a single $f$ admits arbitrarily accurate uniform approximation with two hidden layers at budget $K_0$, whereas every finite shallow budget leaves a positive $L^1$ error. For noninteger $r$ the lower bound in \eqref{eq:one} matches the worst-case uniform rate.

\subsection{The role of the second layer}
Write $x=(z,y)\in\R^D\times\R$, where $D=d-1$. At frequency $N$ we average functions of the form
\begin{equation}\label{eq:introterm}
            U(z)\,\Psi\big(N(y+a\cdot z-t)\big).
\end{equation}
In \eqref{eq:introterm} the scalar coefficient of a shallow ridge becomes an amplitude $U$ that varies along $y+a\cdot z=t$. In the uniform closures of~\cref{sec:profile}, the first layer supplies $U$ and the phase. The second applies a fixed smooth function to the pair, as in E and Wojtowytsch \cite[Section~3.5]{EW}. The Sobolev index $(e+3)/2$ of Mao, Siegel and Xu~\cite{MSX} enters with $e=d-1$ for $U$ and $e=2$ for the composition. \Cref{lem:profile} also controls the bias cost as $N$ grows.

The choice of directions determines the gain. At angular scale $m/N$, with $1\le m\le N$, there are about $P=(N/m)^D$ distinguishable directions. For each direction we shear and retain transverse frequencies of size $O(m)$. Reconstruction costs a factor $P$, but a given frequency occurs on a set of slopes of measure $O(P^{-1})$. Plancherel's theorem and Cauchy--Schwarz reduce the factor for the amplitudes to $\sqrt P$. At unit amplitude, the two bounds in~\cref{sec:average} are
\[
   \underbrace{N^2P}_{\text{affine phases}}
     \qquad\text{and}\qquad
   \underbrace{N\sqrt P\,m^{(D+3)/2}}_{\text{transverse amplitudes}} .
\]
For $m=N^\alpha$ with $1/2<\alpha<2/3$, both are $o(N^{\tau_d})$. Balancing them gives $N^{\sigma_d}$. After summing over frequency bands, we pass to finite networks in~\cref{sec:finite}.

\subsection{Related results}
Ongie et al.\ \cite[Example~4]{OWSS} showed that the pyramid $(1-\norm{x}_1)_+$ on $\R^d$ has infinite shallow representation cost, yet two hidden layers realize it exactly. Wojtowytsch~\cite{Woj} studied the cost of radial bumps as $d$ grows. Parkinson et al.\ \cite{POWS} proved a sample complexity separation under a squared Euclidean weight penalty. We compare uniform approximation rates for entire H\"older balls at fixed $d$.
\par\pagebreak[3]

Nakhleh and Nowak \cite[Section~5.1]{NN} ask how depth affects the metric entropy of variation balls. In our setting, for $\sigma_d<r<\tau_d$, the uniform closure of $\F_2(K_0)$ contains a fixed multiple of the packing~\eqref{eq:pack} by \cref{cor:fixed}. Uniform approximation to within a quarter of the $L^1$ separation preserves at least half that separation in $L^2$. Thus the $L^2$ metric entropy of $\F_2(K_0)$ is at least $c\eps^{-d/r}$ for small $\eps$, exceeding the shallow bound $C\eps^{-d/\tau_d}$~\cite{SX}.

Shi et al.\ \cite[Theorem~4.1]{SCHW} approximate H\"older balls with $r>d/2+1$ by increasing depth while keeping the width and split spectral norm product bounded. In~\cref{cor:fixed} the depth and the budget \eqref{eq:kappa} stay fixed as the width grows. Li and Yang~\cite{LY} study approximation in first-order Sobolev norms.

For $d>2$, E and Wojtowytsch~\cite{EWpoor} proved lower bounds for fixed Lipschitz targets along sequences of norm budgets. For each $0<r<\tau_d$, \cref{th:single} gives the sharp shallow power in $L^1$ for one target at every sufficiently large budget, with a logarithmic loss for integer $r$.

\section{Ridge representations with bias control}\label{sec:profile}

\subsection{Successive convex hulls}

We work with real functions on $Q=[-1,1]^d$. In $C(Q)$, define
\[
 \A_0 := \bigl\{x\mapsto w\cdot x+c \mid \norm{w}_1+|c|\le1,\
                         w_j=0\text{ for some }1\le j\le d\bigr\}.
\]
Each first-layer ridge in this construction omits a coordinate, which may vary from ridge to ridge. This saves one dimension in the parameter net in~\cref{lem:width}. Set
\[
 \B_1=\ac\bigl\{R\circ v \mid v\in\A_0\bigr\},\qquad
 \B_2=\ac\bigl\{R\circ v \mid v\in\B_1\bigr\}.
\]
The bar denotes uniform closure. The absolute convex hull consists of finite linear combinations with sum of absolute coefficients at most one. For $j=1,2$ let
\[
\nrm{u}{j}:=\inf \bigl\{t>0 \mid u\in t\B_j \bigr\},
\]
with value $+\infty$ when the set is empty. Closedness gives $u\in t\B_j$ if $\nrm{u}{j}\le t$ and $t>0$.

Every function in either ball has supremum norm at most one and is $1$-Lipschitz in the maximum norm. Both balls contain the constant one. Since $d\ge2$, each signed coordinate is a difference of two allowed ReLUs, so
\begin{equation}\label{eq:affine}
        \nrm{w\cdot x+c}{1}\le 2\norm{w}_1+|c|.
\end{equation}

If a measurable map $u$ into $C(Q)$ satisfies $u(t)\in a(t)\B_j$ with $a\ge0$ integrable, then $\int u\in(\int a)\B_j$ by convex separation. Since $C(Q)$ is separable, measurability here follows by testing evaluations on a countable dense subset of $Q$.

\subsection{A profile estimate with control of the bias}

The range of the phase in~\eqref{eq:introterm} grows with $N$. We need a bound linear in the input size that also accounts for the biases. We use
\[
  \widehat F(\xi)=\int e^{-2\pi \imath x\cdot\xi}F(x)\,\mathrm dx,
  \qquad
  \norm{F}_{H^s}^2=\int(1+|\xi|^2)^s|\widehat F(\xi)|^2\,\mathrm d\xi .
\]

\begin{lemma}\label[lemma]{lem:profile}
Fix $e\ge1$ and a compact box in $\R^e$. Let $F\in C_c^\infty(\R^e)$ be supported there and set $s=(e+3)/2$. If $\nrm{v_i}{1}\le S$ for $1\le i\le e$, then
\begin{equation}\label{eq:profile}
 \nrm{F(v_1,\ldots,v_e)}{2}\le C(1+S)\norm{F}_{H^s}.
\end{equation}
If the $v_i$ are affine with row sizes at most $S$ and all omit a common coordinate, the same bound holds in $\nrm{\cdot}{1}$. The constant depends only on $e$ and the box.
\end{lemma}

\Needspace{6\baselineskip}

\begin{proof}
For $\omega\in\mathbb S^{e-1}$, set
\[
 p_\omega(u)=\Re\int_0^\infty
        \rho^{e-1}\widehat F(\rho\omega)e^{2\pi \imath \rho u}\, \mathrm d\rho.
\]
Fourier inversion in polar coordinates gives
$F(v)=\int_{\mathbb S^{e-1}}p_\omega(\omega\cdot v)\, \mathrm d\omega$
with surface measure, using counting measure for $e=1$. To control the affine shifts in a ReLU representation, we estimate the first absolute moment
\begin{equation}\label{eq:moment}
 \int_{\mathbb S^{e-1}}\int_\R(1+|t|)|p_\omega''(t)|\, \mathrm dt\, \mathrm d\omega
      \le C\norm{F}_{H^s}.
\end{equation}
Indeed, consider $h_\omega(\rho)=\mathbf 1_{\{\rho>0\}}\rho^{e+1}\widehat F(\rho\omega)$.
Both $h_\omega$ and $h_\omega'$ vanish at zero, including when $e=1$. Thus the second distributional derivative of $h_\omega$ has no boundary mass at zero. Plancherel on the line yields
\[
 \int_{\mathbb S^{e-1}}\int_\R(1+t^4)|p_\omega''(t)|^2\, \mathrm dt\, \mathrm d\omega
 \lesssim\int_{\mathbb S^{e-1}}\int_0^\infty
                   (|h_\omega|^2+|h_\omega''|^2)\,\mathrm d\rho\, \mathrm d\omega .
\]
Each radial derivative that falls on $\rho^{e+1}$ lowers its degree by one. Squaring and dividing by the polar Jacobian $\rho^{e-1}$ gives the powers $e+3$, $e+1$ and $e-1$. The resulting bound is
\[
 C\sum_{|\alpha|\le2}\int_{\R^e}
       \bigl(|\xi|^{e-1}+|\xi|^{e+1}+|\xi|^{e+3}\bigr)
                 |\partial^\alpha\widehat F(\xi)|^2\, \mathrm d\xi
       \lesssim \norm{F}_{H^s}^2 .
\]
For the last inequality, multiplication by $x^\alpha$ on the support of $F$ can be replaced by multiplication by a fixed smooth compactly supported function. This is bounded on $H^s$ by Fourier convolution with a rapidly decreasing kernel. Cauchy--Schwarz and $\int_\R(1+|t|)^2/(1+t^4)\, \mathrm dt<\infty$ prove \eqref{eq:moment}.

By the Riemann--Lebesgue lemma $p_\omega$ and $p_\omega'$ tend to zero at $-\infty$. For almost every $\omega$ we have on the entire real line
\[
           p_\omega(u)=\int_\R p_\omega''(t) R(u-t)\,\mathrm dt .
\]
The integral tends to zero at $-\infty$ by the finite first absolute moment in \eqref{eq:moment}. The difference between the two sides has zero second derivative and is therefore affine. Its limit at $-\infty$ forces it to vanish. Under the first hypothesis, $\omega\cdot v-t$ has first gauge at most $\sqrt e\,S+|t|$. In the affine case the same estimate holds for its row size and the common omitted coordinate is preserved. Positive homogeneity and \eqref{eq:moment} give both assertions.
\end{proof}

\section{Angular averaging}\label{sec:average}

Use coordinates $x=(z,y)\in\R^D\times\R$ with $D=d-1$ and dual variables $(\xi,\eta)$. Let $G$ be a real Schwartz function on $\R^d$ with $\norm{G}_\infty+\norm{G}_2\le1$. Assume its Fourier support lies in
\begin{equation}\label{eq:sector}
    cN\le |\eta|\le CN,\qquad
    \inftyN{\xi}\le C|\eta|,
       \qquad(\xi,\eta)\in\R^D\times\R ,
\end{equation}
where $0<c<C$ are fixed and $N\ge2$. For $1\le m\le N$ write $P=(N/m)^D$. The slope $a$ will range over $\R^D$ with Lebesgue measure.

\begin{proposition}\label[proposition]{prop:avg}
Under these assumptions,
\begin{equation}\label{eq:twocosts}
    \nrm{G|_Q}{2}\lesssim N^2P+N\sqrt P\,m^{(D+3)/2}.
\end{equation}
In particular $\nrm{G|_Q}{2}\lesssim N^{\sigma_d}$.
\end{proposition}

\Needspace{6\baselineskip}

\begin{proof}
Let $\theta\in C_c^\infty(\R^D)$ and $\Psi\in C_c^\infty(\R)$ be real, even functions of integral one. Choose $\Psi$ nonnegative and sufficiently concentrated at zero that $\widehat\Psi(v)$ is bounded away from zero on $|v|\le2C$. Let $\zeta$ be a real even smooth cutoff equal to one near $c\le |v|\le C$, supported in the annulus $c/2<|v|<2C$. On $\supp\zeta$ set
\[
        B(v)=\frac{\zeta(v)|v|^D}{\widehat\Psi(v)}
\]
and extend it by zero. For $a\in\R^D$ define a real function $V_a$ by
\begin{equation}\label{eq:avgV}
 \widehat V_a(\lambda,\eta)=
     \theta(\lambda/m)B(\eta/N)\widehat G(\lambda+a\eta,\eta).
\end{equation}
If $\supp\theta\subset[-R_\theta,R_\theta]^D$, the right side vanishes for $\inftyN{a}>A:=C+R_\theta/c$. The change $(z,t)\mapsto(z,t-a\cdot z)$ has determinant one, and $G(z,t-a\cdot z)$ has Fourier transform $\widehat G(\lambda+a\eta,\eta)$.

\smallskip
\emph{Reconstruction.}
For a fixed $T$ specified below, we have on $Q$
\begin{equation}\label{eq:avgidentity}
      G(z,y)=NP\int_{\R^D}\int_{-T}^{T}
        V_a(z,t)\Psi\big(N(y+a\cdot z-t)\big)\, \mathrm dt\, \mathrm da.
\end{equation}
First integrate over all $t\in\R$. Convolution in the last variable contributes $N^{-1}\widehat\Psi(\eta/N)$. Evaluation at $y+a\cdot z$ restores $\xi=\lambda+a\eta$. The multiplier on the spectrum of $G$ is
\[
  P\widehat\Psi(\eta/N) B(\eta/N)
       \int_{\R^D}\theta\big((\xi-a\eta)/m\big)\, \mathrm da
     =P|\eta/N|^D(m/|\eta|)^D=1 .
\]
This holds for both signs of $\eta$. If $\supp\Psi\subset[-R_\Psi,R_\Psi]$, then $|y+a\cdot z|\le 1+DA$ on $Q$ for the relevant slopes. Thus $T=1+DA+R_\Psi$ suffices. For fixed $N,m$, the bounded slope range and smooth compact frequency supports justify the integrations.

\smallskip
\emph{The cost of the amplitudes.}
The two cutoff factors in \eqref{eq:avgV} act on the sheared input by convolution with dilates of fixed Schwartz kernels. Therefore
\[
\sup_a\inftyN{V_a}\le\norm{\check\theta}_1\norm{\check B}_1=:C_0,
\]
where the check denotes inverse Fourier transform. Set $s=(D+3)/2$. Since $|\lambda|\lesssim m$ on the support and $B$ is bounded, Plancherel in $(z,t)$ and the change $\xi=\lambda+a\eta$ give
\begin{align}
  \int_{\R^D}\int_\R \norm{V_a(\cdot,t)}_{H^s(\R^D)}^2\, \mathrm dt\, \mathrm da
    &\lesssim m^{2s}\int |\widehat G(\xi,\eta)|^2
       \int_{\R^D}|\theta((\xi-a\eta)/m)|^2\, \mathrm da\, \mathrm d\xi\, \mathrm d\eta \notag\\
    &\lesssim m^{2s}/P .\label{eq:avgenergy}
\end{align}
The inner integral equals $(m/|\eta|)^D\norm{\theta}_2^2$. The same Jacobian that normalized \eqref{eq:avgidentity} thus saves a factor $P^{-1}$ in the integral of the squared norms.

\smallskip
\emph{The second hidden layer.}
Choose a fixed cutoff $\chi\in C_c^\infty(\R^D)$ equal to one on $[-1,1]^D$. The affine case of~\cref{lem:profile} applied to $\chi V_a(\cdot,t)$ gives, on $Q$,
\[
       \nrm{V_a(\cdot,t)}{1}\lesssim
              \norm{V_a(\cdot,t)}_{H^s(\R^D)}
\]
since the coordinate map $x\mapsto z$ omits $y$ and multiplication by $\chi$ is bounded on $H^s$. Choose $q\in C_c^\infty(\R)$ equal to the identity on $[-C_0,C_0]$. Apply \eqref{eq:profile} to $F(u,v)=q(u)\Psi(v)$ with $u=V_a(z,t)$ and $v=N(y+a\cdot z-t)$. By \eqref{eq:affine} the integrand in \eqref{eq:avgidentity} costs at most
\[
       C\big(N+\norm{V_a(\cdot,t)}_{H^s(\R^D)}\big).
\]
Cauchy--Schwarz on $\{(a,t)\mid \inftyN{a}\le A,\ |t|\le T\}$ and \eqref{eq:avgenergy} now give
\begin{align*}
 \nrm{G|_Q}{2}
 &\lesssim NP\left(N+
     \left(\int_{\R^D}\int_\R
        \norm{V_a(\cdot,t)}_{H^s(\R^D)}^2\, \mathrm dt\, \mathrm da\right)^{1/2}\right)\\
 &\lesssim NP\big(N+m^s/\sqrt P\big).
\end{align*}
Dividing the two terms in \eqref{eq:twocosts} by $N^{\tau_d}$ and using $P=(N/m)^D$ gives
\[
 N^{D/2}m^{-D}\qquad\text{and}\qquad m^{3/2}/N .
\]
At $m=N^{(d+1)/(2d+1)}$ both equal $N^{-(d-1)/(4d+2)}$. Hence $\nrm{G|_Q}{2}\lesssim N^{\sigma_d}$ by the definition of $\sigma_d$ in~\eqref{eq:threshold}.
\end{proof}

\subsection{Summing the frequency bands}\label{sec:cut}

Choose a real even $\varphi\in C_c^\infty(\R^d)$ equal to one on the unit ball and zero outside the ball of radius two. Write $S_N$ for the operator with multiplier $\varphi(\cdot/N)$, set $\Delta_0=S_1$ and let $\Delta_j=S_{2^j}-S_{2^{j-1}}$ for $j\ge1$.

\begin{lemma}\label[lemma]{lem:bands}
For $\Omega=\BB$ or $Q$, let $h\in\HH^r(\Omega)$ and $n\ge2$. Then there is $g\in C(Q)$ with
\[
  \norm{h-g}_{L^\infty(\Omega)}\le Cn^{-r}
          \qquad\text{and}\qquad \nrm{g}{2}\le C T_r(n),
\]
where $T_r(n)$ is defined in~\eqref{eq:budget}.
\end{lemma}

\begin{proof}
Take a real global extension of $h$ of norm at most two and multiply it by a fixed smooth compactly supported cutoff equal to one on $Q$. Call the result $f$. For $p=2,\infty$ we have
\begin{equation}\label{eq:cut}
  \norm{f-S_N f}_{L^p(\R^d)}\lesssim N^{-r},\qquad
  \norm{\Delta_j f}_{L^p(\R^d)}\lesssim 2^{-jr}.
\end{equation}
The kernel of $S_1$ has integral one and zero moments of every positive order. In the convolution for $S_N f$, subtract the Taylor polynomial of degree $k$ at the evaluation point. For an increment $u$ the remainder is bounded by $C|u|^{k+\beta}$, including $\beta=1$, and vanishes off the union of a fixed compact set and its translate by $u$. Its $L^2$ norm has the same bound. Integration against the absolute value of the rescaled kernel gives \eqref{eq:cut}.

For $j\ge1$, $\Delta_j f$ has Fourier support in a fixed annulus dilated by $N=2^j$. On a neighbourhood of this annulus choose a smooth even partition into $d$ pieces on each of which one coordinate has magnitude at least $cN$. For example, use smooth cutoffs of the squared coordinate ratios $\xi_l^2/|\xi|^2$, vanishing below $1/(2d)$ and positive on $[1/d,1]$, divide by their sum and multiply by a radial cutoff equal to one near the annulus. Each multiplier comes from a fixed smooth compactly supported function by dilation and thus has convolution kernel of uniformly bounded $L^1$ norm.

The pieces are Schwartz since $f$ is compactly supported and the multipliers are smooth and compactly supported. They satisfy \eqref{eq:sector} after permuting coordinates, and their two norms are $O(N^{-r})$. \Cref{prop:avg} applies after rescaling, because the first dictionary is invariant under coordinate permutations. In particular,
\[
   \nrm{(\Delta_j f)|_Q}{2}\lesssim N^{\sigma_d-r}.
\]
For $\Delta_0 f$, choose a fixed smooth compactly supported cutoff $\chi$ equal to one on $Q$. Apply~\cref{lem:profile} to $F=\chi\Delta_0 f$ and $v_i=x_i$ using \eqref{eq:affine}. Differentiating the convolution kernel bounds every required derivative of $\Delta_0 f$. Thus $\nrm{(\Delta_0 f)|_Q}{2}\lesssim 1$. For $J=\lceil\log_2 n\rceil$ set $g=(S_{2^J} f)|_Q$. By \eqref{eq:cut} the error is $O(n^{-r})$, and
\[
   \nrm{g}{2}\le\sum_{j=0}^J\nrm{(\Delta_j f)|_Q}{2}
                    \lesssim\sum_{j=0}^J2^{j(\sigma_d-r)}=T_r(n).\qedhere
\]
\end{proof}

\section{Finite networks and the norm exponent}\label{sec:finite}

\subsection{A width bound uniform over the target ball}

We sample the outer sum. For the inner functions we either sample separately or use one set of ridges for the entire ball.

\begin{lemma}\label[lemma]{lem:width}
Let $T\ge1$ and $0<\eps<1$. Every member of $T\B_2$ admits a uniform $\eps$-approximation by a network with two hidden layers, hidden row sizes at most one and output row size at most $T$. Writing $S=T/\eps$, one may take
\begin{equation}\label{eq:width}
   W\lesssim_d S^4,\qquad\text{or}\qquad
   W\lesssim_d S^{q_d}\quad
               \text{with a common first layer for }T\B_2.
\end{equation}
\end{lemma}
\begin{proof}
Consider a finite absolute convex combination of atoms bounded by one and $1$-Lipschitz on $Q$. It is the expectation of a random signed atom $X$, allowing zero to absorb unused mass. For independent copies $X_l$ put
$Z=k^{-1}\sum_{l=1}^k(X_l-\mathbb E X_l)$.
We claim that
\begin{equation}\label{eq:empirical}
                \mathbb E\inftyN{Z}\lesssim_d k^{-1/2}.
\end{equation}
Use nested grids of mesh $2^{-j}$ in $Q$ and connect each point at level $j\ge1$ to a nearest parent at level $j-1$. There are at most $C_d2^{jd}$ such pairs at level $j$, with separation at most $2^{1-j}$. Hoeffding's inequality for each pair and a union bound give
\[
  \mathbb P\!\left(\max_{\text{level }j\text{ pairs }(x,x')}
      |Z(x)-Z(x')|>u\right)
     \le \min\bigl\{1,C_d2^{jd}\exp(-ck\,2^{2j}u^2)\bigr\}.
\]
Integration, splitting at $u=C_d'2^{-j}\sqrt{(j+1)/k}$, bounds the expected maximum by
\[
  C_d2^{-j}\sqrt{(j+1)/k}.
\]
The finite initial grid costs $O_d(k^{-1/2})$. Telescope along the parent links, use continuity and sum the convergent series to get \eqref{eq:empirical}.

For $0<\eta<1$, choose $k=\lceil C_d\eta^{-2}\rceil$ with $C_d$ large enough for both hulls. Each member of either hull is within $\eta$ of an average of $k$ signed atoms or zeros. First approximate it by a finite combination to error $\eta/2$, and then choose a realization in \eqref{eq:empirical} with error at most $\eta/2$.

For $f\in T\B_2$ take $\eta=\eps/(2T)$. Approximate $f/T$ and then each selected inner function in $\B_1$ by such averages. After rescaling, the approximant is
\[
  \frac{T}{k}\sum_{i=1}^k a_i
       R\!\left(\frac1k\sum_{\ell=1}^k b_{i\ell} R(v_{i\ell}(x))\right),
 \qquad a_i,b_{i\ell}\in\{-1,0,1\},\quad v_{i\ell}\in\A_0 .
\]
A separate first-layer block for each inner sum gives widths $k^2$ and $k$. The second-layer rows have absolute sum at most one and the output row at most $T$. Since $R$ is $1$-Lipschitz, the total error is at most $2T\eta=\eps$.

For a common first layer, keep the outer average. Normalize each nonzero parameter $(w,c)$ in $\A_0$ to unit $\ell^1$ norm, absorbing its size into the coefficient by homogeneity. Since one coordinate of $w$ vanishes, the normalized set is a union of $d$ unit $\ell^1$ spheres in copies of $\R^d$ (including the bias). Their simplex faces have dimension $d-1$, so an $\ell^1$ net of mesh $\eta/2$ needs only $O_d(\eta^{-(d-1)})$ points. Use the corresponding ridges as the first layer. Approximate each inner function within $\eta/2$ by a finite absolute convex combination. Moving each normalized parameter to the net changes the ridge by at most $\eta/2$ on $Q$. Collecting coefficients cannot increase the row sum. The inner error is at most $\eta$ and the widths are $O_d(S^{d-1})$ and $O_d(S^2)$.
\end{proof}

\subsection{Comparison with the conjectured rate}

\begin{proof}[Proof of~\cref{th:main}]
Apply~\cref{lem:bands} and then~\cref{lem:width} with $T=C T_r(n)\ge1$ and $\eps=n^{-r}$. Adding the two approximation errors gives \eqref{eq:upper}, with the stated common widths. The estimate holds on either domain. Further hidden layers can copy the nonnegative channels of the second layer using identity matrices and zero biases, at unit cost per layer.

For $r<\sigma_d$ take $n$ comparable to a sufficiently small multiple of $K^{1/(\sigma_d-r)}$. At $r=\sigma_d$ take $n$ of order $\exp(cK)$ with $c>0$ small. For $r>\sigma_d$ the same finite budget is sufficient for all $n$, so the infimum over widths is zero. Consequently, for $L\ge2$ and all sufficiently large $K$,
\begin{equation}\label{eq:rates}
 E_{L,r}(K)\le
 \begin{cases}
  C K^{-r/(\sigma_d-r)},& 0<r<\sigma_d,\\
  C\exp(-c' K),& r=\sigma_d,\\
  0,&r>\sigma_d.
 \end{cases}
\end{equation}
Since $\sigma_d<\tau_d$, each case gives \eqref{eq:separation} whenever $0<r<\tau_d$.
\end{proof}

The gain in \eqref{eq:separation} holds at polynomial width for every $d\ge2$. Fix $0<r<\tau_d$ and take $n=\lceil K^{1/(\tau_d-r)+\delta}\rceil$. Since $\sigma_d<\tau_d$, \eqref{eq:budget} gives $T_r(n)=o(K)$ for sufficiently small $\delta>0$. Pad to $W=\max\{W_n,\lceil K^{d/(\tau_d-r)}\rceil\}$. The norm term now dominates in \eqref{eq:yz}, while \eqref{eq:upper} gives $\E_{L,r}(W,K)\lesssim K^{-r/(\tau_d-r)-r\delta}$ for $L\ge2$.

\begin{remark}[A finite width in the planar example]\label[remark]{rem:planar}
For $d=2$, the choice $m=N^{3/5}$ gives $P=N^{2/5}$ and both costs in \eqref{eq:twocosts} have order $N^{12/5}$. For $r=1$, the budget at error $O(1/n)$ is therefore $O(n^{7/5})$. The shared first layer in~\cref{th:main} gives width $O(n^{24/5})$. Taking $n$ of order $K^{5/7}$ with a sufficiently small prefactor and padding to $W(K)=\lceil C K^{24/7}\rceil$, we obtain
\[
 W(K)^{-1/2}\lesssim K^{-12/7},\qquad
 \E_{2,1}(W(K),K)\lesssim K^{-5/7}=o(K^{-2/3}).
\]
Thus the gain occurs where the norm term in \eqref{eq:yz} dominates. Achieving the same norm bound with width $O(n^2)$ at error $O(1/n)$ is a separate question.
\end{remark}

\section{The shallow lower bound and separation at fixed budget}\label{sec:shallow}

\subsection{Covering the shallow class}
Write $\mcov(\eps,\F,L^p)$ for the least number of $L^p$ balls of radius $\eps$ covering $\F$. We use the shallow entropy estimate of Siegel and Xu \cite{SX}, in the form recalled in \cite[Remark~4.3]{YZ},
\begin{equation}\label{eq:sx}
 \log\mcov(\eps,\F_1(K),L^2)
      \lesssim (K/\eps)^{d/\tau_d},\qquad 0<\eps\le K .
\end{equation}
To check the inclusion used in \eqref{eq:sx}, write a shallow network as
\[
  \phi(x)=\sum_i a_i R(w_i\cdot x+b_i)+b .
\]
Normalize each nonzero augmented row $(w_i,b_i)$ by its Euclidean length and absorb that length into $a_i$. Represent the constant by $bR(1)$. The total absolute coefficient mass is bounded by
\[
 \sum_i |a_i|\,|(w_i,b_i)|_2+|b|
 \le \Big(\sum_i|a_i|+|b|\Big)\max\{1,\max_i(\norm{w_i}_1+|b_i|)\}
 =\kappa .
\]
Thus $\F_1(K)$ is contained in the shallow variation ball of radius $K$ with Euclidean-normalized parameters. Scaling its unit-ball covering estimate gives \eqref{eq:sx}.

\Needspace{9\baselineskip}
\subsection{A packing stable under translation}
Fix a closed cube of side $a>0$ inside $\BB$. For each integer $n\ge2$ partition it into $n^d$ cubes of side $a/n$ with lower corners $z_i$. Take a nonzero real bump $\psi\in C_c^\infty((0,1)^d)$ and for a sign vector $s\in\{-1,1\}^{n^d}$ put
\begin{equation}\label{eq:bumps}
    u_{n,s}(x)=n^{-r}\sum_{i=1}^{n^d}
          s_i\,\psi\left(\frac{n(x-z_i)}{a}\right).
\end{equation}
For each nonnegative integer $\ell$, all derivatives of order $\ell$ are bounded by $C_\ell n^{\ell-r}$ by disjointness. A fixed small multiple of $u_{n,s}$ belongs to $\HH^r(\BB)$, since the increments of the derivatives of order $k$ are bounded by $C n^{-\beta}\min(1,n|x-y|)$.

There is a set $\mathcal C_n$ of at least $\exp(c n^d)$ such sign vectors with pairwise Hamming distances at least $n^d/4$. Indeed a greedy deletion in dimension $J=n^d$ removes at most $\sum_{l\le J/4}\binom Jl\le 3^{J/4}(4/3)^J$ vectors per choice. By disjointness, distinct $s,s'\in\mathcal C_n$ satisfy
\begin{equation}\label{eq:pack}
      \norm{u_{n,s}-u_{n,s'}}_{L^1(\BB)}
                  \ge c_0 n^{-r}.
\end{equation}
These statements hold with constants independent of $n$.

Translating the whole packing by an arbitrary function preserves these distances. This observation lets us bound the fraction of targets that a given shallow budget can approximate, uniformly in the translate.

\begin{lemma}\label[lemma]{lem:translate}
Let $0<r<\tau_d$. For $s$ uniformly distributed on $\mathcal C_n$, there exist constants $c_1,c_2,c_3>0$ such that for all sufficiently large $n$, every $b>0$ and every $h\in L^1(\BB)$,
\begin{equation}\label{eq:translate}
 \mathbb P\!\left\{e_{1,1}\big(h+b u_{n,s},\,c_2 b n^{\tau_d-r}\big)
                    < c_1 b n^{-r}\right\}\le\exp(-c_3 n^d).
\end{equation}
\end{lemma}
\begin{proof}
Put $\rho=c_1 b n^{-r}$ and $K=c_2 b n^{\tau_d-r}$. Choose $c_1$ so that $4c_1<c_0$. By \eqref{eq:pack} the translated functions have mutual $L^1$ distances greater than $4\rho$. Cover $\F_1(K)$ by $L^2$ balls of radius $\rho$. Every target with $e_{1,1}<\rho$ lies within $2\rho$ in $L^1$ of a centre, since $\norm{\cdot}_1\le\norm{\cdot}_2$ for the normalized measure. A centre can account for at most one such target.

For $n$ sufficiently large, $\rho\le K$. By \eqref{eq:sx} the logarithm of the number of centres in a minimal cover is bounded by
\[
 C(K/\rho)^{d/\tau_d}=C(c_2/c_1)^{d/\tau_d}n^d\le (c/2)n^d
\]
if $c_2$ is sufficiently small, where $\log\#\mathcal C_n\ge c n^d$. Dividing the number of centres by $\#\mathcal C_n$ proves \eqref{eq:translate} with $c_3=c/2$.
\end{proof}

\subsection{The sharp shallow rate}
For $0<r<\tau_d$ take $h=0$ in~\cref{lem:translate} and fix $b$ small enough that every $b u_{n,s}$ belongs to $\HH^r(\BB)$. Given large $K$, let
$n=\lceil(K/(c_2 b))^{1/(\tau_d-r)}\rceil$. At least one target has $L^1$ error at least $c_1 b n^{-r}$ at budget $c_2 b n^{\tau_d-r}\ge K$. This also bounds its uniform error from below at budget $K$, independently of the width. With \eqref{eq:yz} we get
\begin{equation}\label{eq:shallow}
         E_{1,r}(K)\asymp K^{-r/(\tau_d-r)}
                     \qquad(0<r<\tau_d).
\end{equation}

\begin{proof}[Proof of~\cref{cor:fixed}]
For $\sigma_d<r<\tau_d$, $T_r(n)$ is bounded independently of $n$. In~\cref{th:main} take $n$ comparable to a sufficiently large multiple of $\eps^{-1/r}$. Then $S=O(\eps^{-1})$, giving the common first layer and the width bound at a fixed budget $K_0$. Use \eqref{eq:shallow} and let $\eps\downarrow0$.
\end{proof}

\Needspace{15\baselineskip}

\section{One target at every sufficiently large budget}\label{sec:single}

The packing in~\cref{sec:shallow} provides many hard functions at each scale. We choose one function at every dyadic scale and sum them. When all but one term are fixed, their sum plays the role of the translate $h$ in~\cref{lem:translate}. This avoids estimating the other scales as perturbations.

\begin{proof}[Proof of~\cref{th:single}]
\emph{Regularity of the target.}
Put $n_j=2^j$ and $w_j=(1+j)^{-\mu}$. Independently choose $s_j$ uniformly from $\mathcal C_{n_j}$ and define on $\R^d$
\begin{equation}\label{eq:series}
                 f=c_*\sum_{j=1}^\infty w_j u_{n_j,s_j}.
\end{equation}
Choose $c_*>0$ so that every realization has global $C^{k,\beta}$ norm at most one. For $\beta=1$ this follows from $\sum_j w_j<\infty$ and the uniform bound on the individual $C^{k,1}$ norms. For $0<\beta<1$ the derivatives through order $k$ converge uniformly by the bounds after \eqref{eq:bumps}. For increments of the order-$k$ derivatives at distance $0<t\le1$, choose $J$ with $2^J\le 1/t<2^{J+1}$. The sum of the increments is bounded by a constant times
\[
 \sum_{j\ge1}2^{-j\beta}\min(1,2^j t) = t\sum_{j=1}^{J}2^{j(1-\beta)}+\sum_{j>J}2^{-j\beta}\lesssim t^\beta .
\]
This proves the assertion, including the case $k=0$.

\emph{A lower bound at dyadic scales.}
Set $b_j=c_*w_j$ and, using the constants of~\cref{lem:translate},
\[
  \eps_j=c_1 b_j n_j^{-r},\qquad K_j=c_2 b_j n_j^{\tau_d-r}.
\]
Fix $j$ and condition on all $s_i$ for $i\ne j$. The sum $h_j=\sum_{i\ne j} b_i u_{n_i,s_i}$ is then fixed, while $s_j$ is still uniform on $\mathcal C_{n_j}$. Applying the lemma to $f=h_j+b_j u_{n_j,s_j}$ gives
\[
  \mathbb P\!\left\{e_{1,1}(f,K_j)<\eps_j\,\middle|\,(s_i)_{i\ne j}\right\}
      \le \exp(-c_3 n_j^d)
\]
for all sufficiently large $j$. The events are measurable because the series converges uniformly and distance to $\F_1(K_j)$ is $1$-Lipschitz in $L^1$. The unconditional probabilities satisfy the same summable bound. The first Borel--Cantelli lemma gives, almost surely,
\[
                 e_{1,1}(f,K_j)\ge\eps_j
                       \quad\text{for all sufficiently large }j.
\]

\emph{Passage to every budget.}
Fix one such realization. Since $K_{j+1}/K_j\to 2^{\tau_d-r}>1$, for every sufficiently large $K$ we can choose $j$ with $K_j\le K<K_{j+1}$. Monotonicity gives $e_{1,1}(f,K)\ge\eps_{j+1}$. Now $\log K\asymp j$ and $K\asymp w_j n_j^{\tau_d-r}$, so
\[
 \eps_{j+1}\asymp w_j n_j^{-r}
       \asymp K^{-r/(\tau_d-r)} w_j^{\tau_d/(\tau_d-r)}
       \asymp K^{-r/(\tau_d-r)}(\log K)^{-\mu\tau_d/(\tau_d-r)} .
\]
This proves \eqref{eq:one}. Since $e_{2,\infty}(f,K)\le E_{2,r}(K)$, the bounds in \eqref{eq:rates} give a strictly smaller order in every case, even after the logarithmic loss at integer smoothness.
\end{proof}

\Needspace{7\baselineskip}
\subsection*{Two examples on the disk}
For $d=2$, $r=1$ and $\mu=2$, there is one Lipschitz function $f$ for which, at all sufficiently large $K$,
\[
    e_{1,1}(f,K)\gtrsim K^{-2/3}(\log K)^{-10/3},
         \qquad e_{2,\infty}(f,K)\lesssim K^{-5/7}.
\]
The logarithmic loss comes from summing the Lipschitz constants of the weighted terms in \eqref{eq:series}. The worst-case comparison in \eqref{eq:shallow} has no such loss.

\Needspace{10\baselineskip}
For the smoother example, take $r=49/20$. Since
\[
 \sigma_2=\frac{12}{5}<\frac{49}{20}<\frac52=\tau_2,
 \qquad \frac{r}{\tau_2-r}=49,
\]
\cref{th:single}, \cref{cor:fixed} and \eqref{eq:shallow} give a single $f\in\HH^{49/20}(\mathbb B^2)$ with
\[
    e_{1,1}(f,K)\asymp K^{-49},\qquad e_{2,\infty}(f,K_0)=0 .
\]
Thus even for this one $C^{2,9/20}$ function the shallow budget required for mean absolute error $\eps$ grows as $\eps^{-1/49}$. At the fixed budget $K_0$, two hidden layers attain uniform error $\eps$ with width $O(\eps^{-2})$. Positivity of the shallow error for every finite budget follows by monotonicity.

\section*{Declarations}

\noindent\textbf{Competing interests.} No competing interests to declare. \par\smallskip

\noindent\textbf{Data availability.} This work is theoretical. No datasets were generated or analyzed.\par\smallskip

\noindent\textbf{Use of artificial intelligence.}
The main idea behind this paper originated with the author while investigating a generalization of the results in \cite{JWY}. OpenAI's Codex was used to assist in checking the mathematical arguments, drafting and organizing technical proof details, and revising the exposition. The author independently read and verified every proof and takes full responsibility for the content of the manuscript.\par

\begingroup\linespread{1}\selectfont

\endgroup


\begin{thebibliography}{99}

\bibitem{EW} W. E and S. Wojtowytsch.
\href{https://doi.org/10.4208/csiam-am.20-211}{On the Banach spaces associated with multi-layer ReLU networks: function representation, approximation theory and gradient descent dynamics}.
\textit{CSIAM Trans. Appl. Math.} \textbf{1} (2020), 387--440.

\bibitem{EWpoor} W. E and S. Wojtowytsch.
\href{https://doi.org/10.1007/s40687-020-00233-4}{Kolmogorov width decay and poor approximators in machine learning: shallow neural networks, random feature models and neural tangent kernels}.
\textit{Res. Math. Sci.} \textbf{8} (2021), article 5.

\bibitem{JWY} Y. Jiao, Y. Wang and Y. Yang.
\href{https://doi.org/10.1016/j.acha.2023.03.004}{Approximation bounds for norm constrained neural networks with applications to regression and GANs}.
\textit{Appl. Comput. Harmon. Anal.} \textbf{65} (2023), 249--278.

\bibitem{LY} X. Li and Y. Yang.
\href{https://arxiv.org/abs/2609.19937}{Error bounds in Sobolev norms for approximations with norm constrained ReLU neural networks}.
Preprint, arXiv:2609.19937 (2026).

\bibitem{MSX} T. Mao, J. W. Siegel and J. Xu.
\href{https://doi.org/10.1137/24M1686693}{Approximation rates for shallow ReLU$^k$ neural networks on Sobolev spaces via the Radon transform}.
\textit{SIAM J. Math. Anal.} \textbf{58} (2026), 1171--1186.

\bibitem{NN} J. Nakhleh and R. D. Nowak.
\href{https://arxiv.org/abs/2607.05546}{Deep neural variation spaces: a unifying perspective on depth and complexity}.
Preprint, arXiv:2607.05546 (2026).

\bibitem{OWSS} G. Ongie, R. Willett, D. Soudry and N. Srebro.
\href{https://openreview.net/pdf?id=H1lNPxHKDH}{A function space view of bounded norm infinite width ReLU nets: the multivariate case}.
In \textit{8th International Conference on Learning Representations} (2020).

\bibitem{POWS} S. Parkinson, G. Ongie, R. Willett, O. Shamir and N. Srebro.
\href{https://proceedings.mlr.press/v247/parkinson24a.html}{Depth separation in norm-bounded infinite-width neural networks}.
In \textit{Proc.\ 37th Conf.\ Learning Theory}, PMLR \textbf{247} (2024), 4082--4114.

\bibitem{SCHW} J. Shi, Z. Chen, J. Huang and H. Wang.
\href{https://arxiv.org/abs/2611.23979}{Optimal deep nonparametric regression with uniformly bounded Lipschitz constants}.
Preprint, arXiv:2611.23979 (2026).

\bibitem{SX} J. W. Siegel and J. Xu.
\href{https://doi.org/10.1007/s10208-022-09595-3}{Sharp bounds on the approximation rates, metric entropy, and $n$-widths of shallow neural networks}.
\textit{Found. Comput. Math.} \textbf{24} (2024), 481--537.

\bibitem{Woj} S. Wojtowytsch.
\href{https://www.jmlr.org/papers/v25/22-1296.html}{Optimal bump functions for shallow ReLU networks: weight decay, depth separation, curse of dimensionality}.
\textit{J. Mach. Learn. Res.} \textbf{25} (2024), no.~27, 1--49.

\bibitem{YZ} Y. Yang and D.-X. Zhou.
\href{https://doi.org/10.1007/s00365-024-09679-z}{Optimal rates of approximation by shallow ReLU$^k$ neural networks and applications to nonparametric regression}.
\textit{Constr. Approx.} \textbf{62} (2025), 329--360.

\end{thebibliography}
\end{document}